\documentclass{article}
\usepackage[T1]{fontenc}
\usepackage[utf8]{inputenc}
\usepackage{amsmath,amssymb,mathtools,amsthm}
\usepackage{graphicx,subcaption,booktabs,array,multirow}
\usepackage{microtype,enumitem,placeins}
\usepackage{hyperref}

\usepackage[preprint]{icml2027}
\newcommand{\AuthorNames}{%
  Zekai Zhang\textsuperscript{1}\qquad
  Pengfei Xiong\textsuperscript{2}\qquad
  Huishuai Zhang\textsuperscript{1}\qquad
  Dongyan Zhao\textsuperscript{1}}
\newcommand{\Affiliations}{%
  \textsuperscript{1}Peking University\qquad
  \textsuperscript{2}Independent Researcher}
\hypersetup{pdfauthor={Zekai Zhang, Pengfei Xiong, Huishuai Zhang, Dongyan Zhao}}
\renewcommand{\bottomtitlebar}{\vskip .18in\hrule height1pt\vskip .16in}
\AtBeginDocument{%
  \clubpenalty=10000 \widowpenalty=10000
  \parfillskip=0pt plus .73\columnwidth
}
\makeatletter
\icml@noticeprintedtrue
\makeatother

\ifdefined\pdfgentounicode
  \input{glyphtounicode}
\fi
\newtheorem{proposition}{Proposition}
\newcommand{\method}{VAE-Loop}
\newcommand{\RLR}{RLR}
\newcommand{\RLRC}{RLR-C}

\icmltitlerunning{VAE-Loop: Reducing Reconstruction Drift in Autoencoders}
\begin{document}
\twocolumn[
\icmltitle{VAE-Loop: Reducing Reconstruction Drift in Autoencoders\texorpdfstring{\\}{ }via Efficient Inference-Time Scaling}
{\centering
  {\large\bfseries\AuthorNames\par}
  \vskip 4pt
  {\normalsize\Affiliations\par}
  \vskip 13pt}
]
\raggedbottom
\newlength{\usualfloatsep}
\setlength{\usualfloatsep}{\textfloatsep}
\setlength{\textfloatsep}{12pt plus 2pt minus 2pt}
\begin{abstract}
Modern autoencoders can reconstruct images and videos with high fidelity, yet details preserved on the first pass can disappear over repeated reconstructions, even without edits. To reduce this reconstruction drift, we introduce \method{}, a framework that scales inference computation while keeping the autoencoder weights fixed. Our central idea is to keep the input encoding fixed as a target while refining the latent representation passed to the decoder. Richardson Latent Refinement (\RLR{}) re-encodes each reconstruction and uses the discrepancy from this target to guide the next update. Since corrections estimated independently at adjacent rounds tend to align, Cross-Round Richardson Latent Refinement (\RLRC{}) carries the correction forward and updates it periodically. Increasing \RLR{} from one to two steps per round lowers final LPIPS on all four image and four video autoencoders tested; after 100 image reconstruction rounds, four steps reduce mean final LPIPS by 81.8\% relative to one. With one update every four rounds, \RLRC{} reduces the encoder and decoder budgets by 58.3\% relative to two-step \RLR{} while achieving lower final LPIPS on all four image models.
\end{abstract}
\unskip
\begin{figure}[!t]
  \centering
  \includegraphics[width=\linewidth]{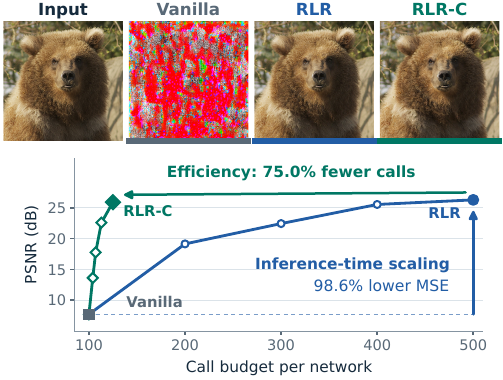}
  \caption{\textbf{Reconstruction quality and cost after 100 rounds.} Filled markers correspond to the FLUX.2 reconstructions above. Four-step RLR reduces mean squared error (MSE) relative to the input by 98.6\% compared with Vanilla reconstruction. RLR-C updates every four rounds and cuts the per-network budget by 75\% (125 vs.\ 500) at a cost of 0.38\,dB in PSNR.}
  \label{fig:banner}
\end{figure}
\section{Introduction}
\label{sec:introduction}

Modern variational autoencoders (VAEs) reconstruct images and videos with high fidelity, making them a key component of latent generative models~\cite{ldm,cogreport}. Yet a VAE that faithfully reconstructs an image once may fail to preserve it over repeated passes. Even without edits, fine textures can fade and artifacts can emerge as the VAE reconstructs its own output~\cite{reed,srdrr}. We refer to this gradual departure from the first reconstruction as \emph{reconstruction drift}. In multi-turn editing, for example, a user may modify only a foreground object, yet the entire image passes through the VAE at each turn. Over successive turns, fine textures can disappear even in parts of the background that the user never edited.

Existing approaches mitigate reconstruction drift by fine-tuning the autoencoder~\cite{reed,alignment}, training a network to predict corrections~\cite{srdrr}, or adjusting the current latent representation using statistics from earlier rounds~\cite{vaelfa}. In each case, any error left in the reconstruction becomes part of the next input. Measuring the discrepancy before the next round gives us an opportunity to correct the current output. This raises a question: \emph{Can we reduce reconstruction drift by spending more computation at inference time while keeping the VAE frozen?}

The VAE itself provides a signal for refining each reconstruction. When we decode a latent representation and re-encode the resulting image, the new encoding typically differs from the original. We study this discrepancy over 100 rounds on four image VAEs and make two observations (Figure~\ref{fig:drift}). \emph{Within a round}, four refinement steps reduce the mean residual to 8--13\% of its initial value across the four VAEs. \emph{Across rounds}, corrections computed independently for adjacent rounds point in nearly the same direction. Their alignment weakens as the gap between rounds grows.

These observations lead us to \textbf{\method{}}, a framework for reducing reconstruction drift through inference-time scaling. Our central idea is to \emph{keep the target encoding fixed while refining the decoder input}. Specifically, we introduce \textbf{Richardson Latent Refinement (\RLR{})}, which takes the encoding of the current image as its target. At each step, \RLR{} decodes the current candidate and re-encodes the resulting image. Following Richardson iteration, it adds the difference between the target and the new encoding to the candidate. Each additional step thus addresses the residual left by the previous one.

Applying several refinement steps at every round is expensive, particularly when consecutive rounds require similar corrections. We therefore introduce \textbf{Cross-Round Richardson Latent Refinement (\RLRC{})}. While the target changes with each input, the correction can carry over from one round to the next. \RLRC{} adds the previous correction to the current target and periodically takes one \RLR{} step to update the correction as its direction evolves. Between updates, it reuses the correction without any additional calls to the encoder~or~decoder.

We evaluate \method{} on four image and four video autoencoders. After 100 rounds, mean final LPIPS across the four image models falls by 81.8\%, from 0.320 with one \RLR{} step per round to 0.058 with four. With one update every four rounds, \RLRC{} reduces the encoder and decoder budgets by 58.3\% relative to two-step \RLR{} and achieves lower final LPIPS on all four image models.

Our contributions are:
\begin{itemize}[leftmargin=*,itemsep=4pt,topsep=3pt,parsep=0pt]
\item We show that iterative correction reduces latent residuals within a round and that corrections estimated independently at nearby rounds are closely aligned.
\item We introduce \RLR{}, which uses the frozen autoencoder's own feedback to improve reconstruction by refining the decoder input at inference time.
\item We introduce \RLRC{}, which carries a latent correction across rounds and updates it periodically to reduce the number of encoder and decoder calls.
\item We evaluate \method{} on eight image and video autoencoders and measure how refinement depth and update frequency affect quality and cost.
\end{itemize}
\section{Related Work}
\label{sec:related_work}

\subsection{Variational Autoencoders for Visual Generation}
Latent diffusion models use VAEs to reduce generation costs~\cite{ldm,sdxlreport}. In Qwen-Image~\cite{qwenreport,qwen2report}, spatial compression must preserve fine detail~\cite{qwenvae2report}. Video models such as Step-Video-T2V~\cite{stepvideo} also compress across frames~\cite{cogreport,hunyuanreport,wanreport,ltxreport}. We study how well these details survive repeated reconstruction.

\subsection{Multi-Round Reconstruction}
In multi-turn editing, even regions that a user leaves untouched pass through the autoencoder at every turn~\cite{reed}. One way to preserve their content is to train the autoencoder for consistency across rounds. REED-VAE~\cite{reed} fine-tunes the decoder to keep later reconstructions close to the first. Encoder--Decoder Manifold Alignment~\cite{alignment} encourages consistency in latent space by training the autoencoder to recover a latent code after decoding and re-encoding. SRD-RR~\cite{srdrr} instead freezes the autoencoder and learns a correction to the initial latent from a short reconstruction trajectory.

Several methods preserve content during editing without additional training. VAE-LFA~\cite{vaelfa} aligns the low-frequency statistics of the current latent with a moving average of those from earlier rounds. D\'ej\`a-VAE~\cite{deja} uses a pseudo-invertible encoder and latent back-projection to preserve information when an image is decoded and then re-encoded.

Like SRD-RR, \method{} uses the response of a frozen autoencoder to its own output. Instead of learning to predict a correction from a sequence of reconstructions, we compute it directly from the current reconstruction. Within a round, \RLR{} compares the re-encoded reconstruction with the fixed input encoding and uses the difference to refine the decoder input. Whereas VAE-LFA tracks latent statistics across rounds, \RLRC{} carries forward the correction itself. Corrections estimated independently at adjacent rounds tend to align, so \RLRC{} only needs to refresh the correction periodically. This lets several rounds share the cost of one refinement step.
\begin{figure*}[!t]
\centering
\includegraphics[width=\linewidth]{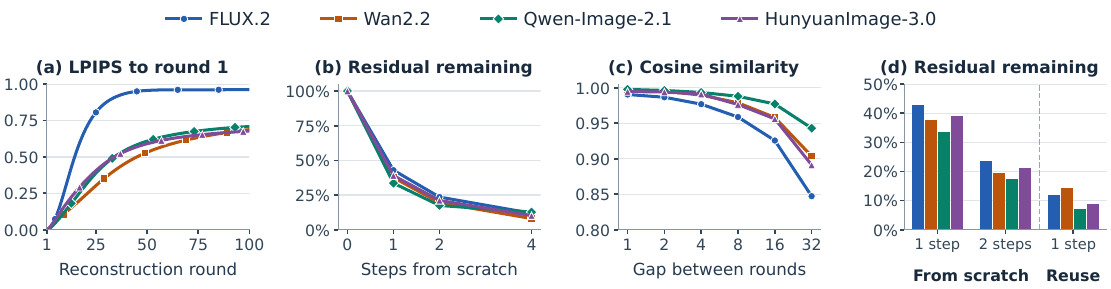}
\caption{\textbf{Refining and reusing latent corrections on 100 COCO images.}
(a) Without correction, reconstructions drift away from the first output.
(b) Additional steps reduce the latent residual.
(c) Independently estimated corrections point in similar directions at nearby rounds.
(d) On all four VAEs, one step from the previous correction leaves a smaller mean residual than two steps from scratch. In (b) and (d), 100\% denotes the mean residual before any correction.}
\label{fig:drift}
\end{figure*}
\section{Preliminaries}
\label{sec:preliminary}

\subsection{Multi-Round Reconstruction}
Given an image or video $x_0$, we repeatedly apply a frozen encoder $E$ and decoder $D$. At round $t$, we reconstruct the previous output $x_{t-1}$ as follows:
\begin{equation}
z_t=E(x_{t-1}),\qquad x_t=D(z_t).
\label{eq:multiround-reconstruction}
\end{equation}
We measure fidelity to the original input $x_0$. To isolate the drift introduced by subsequent rounds, we use the first reconstruction $x_1$ as the reference.

Re-encoding $x_t$ gives the latent code for the next round:
\begin{equation}
z_{t+1}=E(D(z_t))=G(z_t),\qquad G=E\circ D.
\label{eq:G}
\end{equation}
If $G(z_t)=z_t$, the next round reproduces the same output. In practice, decoding and re-encoding often shift the latent code. To compensate for this shift, we keep $z_t$ fixed and seek a decoder input $s$ such that $G(s)$ is close to $z_t$.

\subsection{Richardson Iteration}
Richardson iteration~\cite{richardson} seeks a solution to $Au=b$ by adding a scaled residual $b-Au^k$ to the current estimate $u^k$. For a nonlinear equation $\mathcal A(u)=b$, the same principle gives
\begin{equation}
u^{k+1}=u^k+\alpha\bigl[b-\mathcal A(u^k)\bigr],
\label{eq:nonlinear-richardson}
\end{equation}
where $\alpha>0$ denotes the correction scale. Each step requires only one forward evaluation of $\mathcal A$.

Setting $b=z_t$ and $\mathcal A=G$ gives the residual $z_t-G(s)$. Starting from $s=z_t$, the first step counteracts the shift in Equation~\eqref{eq:G}. Subsequent steps refine $s$ against the same target using the remaining residual. Appendix~\ref{app:richardson-convergence} gives conditions for geometric residual decay and relates refinement depth to drift across rounds.
\setlength{\textfloatsep}{\usualfloatsep}
\flushbottom
\begin{figure*}[!t]
\centering
\includegraphics[width=\textwidth]{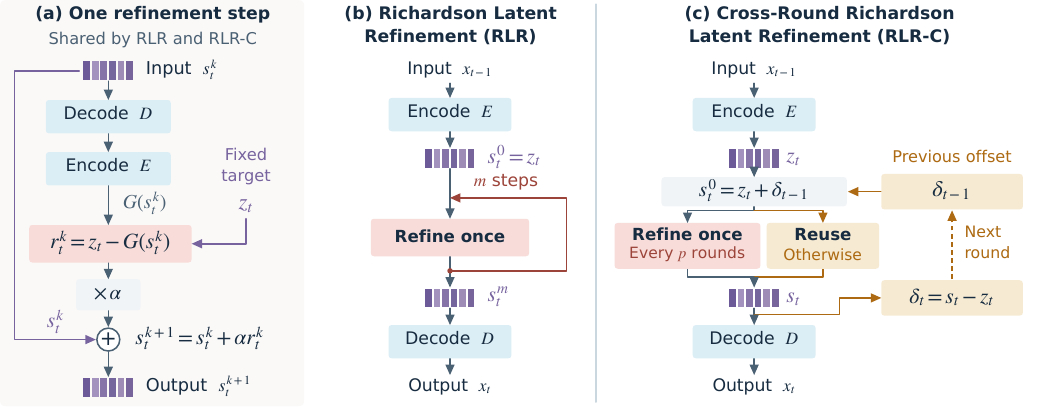}
\caption{\textbf{VAE-Loop refines the decoder input while keeping the encoder and decoder frozen.}
(a) One step adds the scaled residual between the target and the re-encoded reconstruction to the current input.
(b) \RLR{} starts from $z_t$ and repeats this step $m$ times.
(c) \RLRC{} first adds the previous offset. It takes one step every $p$ rounds and otherwise reuses the offset without an extra pass. The dashed arrow carries $\delta_t=s_t-z_t$ to the next round.}
\label{fig:method}
\end{figure*}
\section{Empirical Observations}
\label{sec:drift}
We reconstruct 100 COCO images for 100 rounds with FLUX.2, Wan2.2, Qwen-Image-2.1, and HunyuanImage-3.0. Without correction, mean LPIPS to the first reconstruction rises from less than 0.010 at round two to 0.678--0.963 at round 100 (Figure~\ref{fig:drift}a).

\subsection{Within-Round Refinement}
We first examine how effectively Richardson iteration corrects the latent shift within a single round. We sample five targets per image from a trajectory that updates the stored correction every round. For each fixed target $z_t$, we restart at $s=z_t$ and apply Equation~\eqref{eq:nonlinear-richardson} with $\alpha=1$.

As shown in Figure~\ref{fig:drift}b, the mean relative residual $\|z_t-G(s)\|_2/\|z_t\|_2$ falls to 34--43\% of its initial value after one step, 17--24\% after two, and 8--13\% after four. Each step costs one encoder and one decoder call. The similarity of consecutive inputs suggests a way to share this computation across rounds.

\subsection{Cross-Round Reuse}
To assess whether nearby rounds require similar corrections, we estimate each offset $c_t=s-z_t$ independently by taking two steps from $s=z_t$. Mean cosine similarity between offsets drops from 0.990--0.998 for adjacent rounds to 0.847--0.943 at a gap of 32 rounds (Figure~\ref{fig:drift}c).

For the same targets, one step from the previous round's stored offset leaves a smaller mean residual than two steps from scratch on all four VAEs (7--14\% vs.\ 17--24\% of the initial value; Figure~\ref{fig:drift}d). This result motivates reusing the previous correction. The gradual loss of alignment over longer intervals suggests updating it periodically.

\begingroup
\setlength{\abovedisplayskip}{9pt plus 1pt minus 2pt}
\setlength{\belowdisplayskip}{9pt plus 1pt minus 2pt}
\setlength{\abovedisplayshortskip}{5pt}
\setlength{\belowdisplayshortskip}{7pt}
\section{Method}
\label{sec:method}

As shown in Figure~\ref{fig:method}, \method{} uses the same refinement step in two ways. \RLR{} repeats it within a round. \RLRC{} carries the correction across rounds and periodically updates it. Algorithm~\ref{alg:vae-loop} summarizes both procedures.

\subsection{Richardson Latent Refinement}
\label{sec:rlr}
Decoding and re-encoding the input code $z_t=E(x_{t-1})$ can shift it away from its original value. We fix $z_t$ and refine the decoder input $s_t$ to satisfy
\begin{equation}
G(s_t)=E(D(s_t))\approx z_t.
\label{eq:inverse}
\end{equation}

We initialize $s_t^0=z_t$. At step $k$, we decode the current candidate and re-encode the result. The difference between the target and the recovered code gives the residual for the Richardson update (Figure~\ref{fig:method}a):
\begin{equation}
\begin{array}{@{}l@{\;}c@{\;}l@{}}
r_t^k & = & z_t-E(D(s_t^k)),\\[2pt]
s_t^{k+1} & = & s_t^k+\alpha r_t^k .
\end{array}
\label{eq:rlr}
\end{equation}
For $\alpha=1$, the first step gives $s_t^1=z_t-[G(z_t)-z_t]$. It subtracts the shift induced by decoding and re-encoding $z_t$. If the shift changes little around $z_t$, this single step cancels most of it. Each subsequent step corrects the residual left by the preceding one (Appendix~\ref{app:richardson-convergence}).

After $m$ steps, we decode $s_t=s_t^m$ to obtain $x_t$. Each round starts from its own target (Figure~\ref{fig:method}b).

\subsection{Cross-Round Richardson Latent Refinement}
\label{sec:ccr}
Section~\ref{sec:drift} shows that corrections estimated independently at adjacent rounds point in nearly the same direction. We therefore transfer the correction $\delta_{t-1}=s_{t-1}-z_{t-1}$ rather than the previous decoder input $s_{t-1}$. We add this offset to the current target:
\begin{equation}
s_t^0=z_t+\delta_{t-1}.
\label{eq:ccr}
\end{equation}

As the gap between rounds grows, the corrections become less aligned (Figure~\ref{fig:drift}c). We therefore refresh the offset every $p$ rounds. At each refresh, we take one step from $s_t^0$ and store $\delta_t=s_t^1-z_t$.

\newpage
Equations~\eqref{eq:rlr} and~\eqref{eq:ccr} give the offset update:
\begin{equation}
\delta_t=\delta_{t-1}+\alpha\bigl[z_t-G(z_t+\delta_{t-1})\bigr].
\label{eq:stored_offset}
\end{equation}
The term in brackets measures the residual \emph{after} applying the previous correction. Between refreshes, we keep $\delta_t=\delta_{t-1}$ and skip the residual evaluation. In either case, the decoder receives the current encoding plus the updated or reused offset, $s_t=z_t+\delta_t$.

Both methods use Vanilla in the first round. We set $\delta_1=0$ and refresh at rounds $t=2+jp$ for integers $j\geq0$ (Figure~\ref{fig:method}c). The offset computed at round 2 is reused for the next $p-1$ rounds. At round $2+p$, we refine $z_{2+p}+\delta_2$.

When $p=1$, \RLRC{} and one-step \RLR{} use the same number of calls. They differ only in the starting point: $z_t+\delta_{t-1}$ for \RLRC{} and $z_t$ for \RLR{}.

\subsection{Computational Cost}
\label{sec:cost}
Each reconstruction or refinement step costs one encoder and one decoder call. Over $T$ rounds, Vanilla uses $C_{\mathrm{Vanilla}}=T$ calls per network. We budget refinement across all $T$ rounds, including the initial Vanilla pass. Relative to Vanilla, the per-network budgets are
\begin{equation}
\begin{aligned}
\frac{C_{\mathrm{RLR}}}{C_{\mathrm{Vanilla}}}
&=\frac{T(1+m)}{T}=1+m,\\[4pt]
\frac{C_{\mathrm{RLR\text{-}C}}}{C_{\mathrm{Vanilla}}}
&=\frac{T+\lceil T/p\rceil}{T}\approx 1+\frac{1}{p}.
\end{aligned}
\label{eq:relative-cost}
\end{equation}
\endgroup

\clearpage
\setlength{\intextsep}{9pt}
\begin{algorithm}[H]
\caption{VAE-Loop: \RLR{} and \RLRC{}}
\label{alg:vae-loop}
\small
\begin{algorithmic}[1]
\REQUIRE Input $x_0$, rounds $T$, correction scale $\alpha$, frozen $E,D$
\item[] \textbf{Mode:} \RLR{} ($m$ steps) or \RLRC{} (period $p$)
\STATE $x_1\gets D(E(x_0))$; \quad $\delta\gets 0$
\FOR{$t=2,\ldots,T$}
  \STATE $z\gets E(x_{t-1})$
  \IF{mode is \RLR{}}
    \STATE $s\gets z$
    \FOR{$k=1,\ldots,m$}
      \STATE $s\gets s+\alpha[z-E(D(s))]$
    \ENDFOR
  \ELSE
    \STATE $s\gets z+\delta$ \hfill \textit{Reuse the offset}
    \IF{$(t-2)\bmod p=0$}
      \STATE $s\gets s+\alpha[z-E(D(s))]$
      \STATE $\delta\gets s-z$ \hfill \textit{Refresh the offset}
    \ENDIF
  \ENDIF
  \STATE $x_t\gets D(s)$
\ENDFOR
\STATE \textbf{return} $x_1,\ldots,x_T$
\end{algorithmic}
\end{algorithm}

\raggedbottom
\section{Experiments}
\label{sec:experiments}

We evaluate whether inference-time refinement reduces reconstruction drift in image and video VAEs. We then ask how fidelity scales with computation and how much computation we can save by sharing corrections across rounds.

\subsection{Experimental Setup}
\paragraph{Evaluation protocol.}
We repeatedly feed each reconstruction back into the same autoencoder, using identical test inputs across methods. For images, we run 100 rounds on 100 COCO validation images~\citep{coco} at $512\times512$ resolution using the VAEs from FLUX.2~\citep{fluxklein}, Qwen-Image-2.1~\citep{qwen21report}, HunyuanImage-3.0~\citep{hy3model}, and Wan2.2~\citep{wan22model}. For video, we run 20 rounds on 30 clips from MCL-JCV~\citep{mcljcv}. Each clip contains 17 frames at $480\times832$ resolution. The four video VAEs come from Wan2.1~\citep{wanreport}, LTX-Video~\citep{ltxreport}, HunyuanVideo~\citep{hunyuanreport}, and CogVideoX~\citep{cogreport}.

We measure LPIPS~\citep{lpips}, PSNR (dB), and SSIM against the original input, averaging frame scores within each clip. We weight VAEs equally in aggregate results. E/D Budget denotes the encoder and decoder budgets per input (Equation~\eqref{eq:relative-cost}).

\begin{table*}[t]
\centering
\newcommand{\poolgroup}[1]{%
  \noalign{\vskip 1.5pt}%
  \multicolumn{14}{@{}l@{}}{\makebox[0pt][l]{\colorbox[gray]{0.94}{%
    \makebox[\dimexpr\linewidth-2\fboxsep\relax][l]{\hspace{2pt}\strut\textbf{#1}}}}}\\[1pt]}
\caption{\textbf{Image reconstruction after 100 rounds on COCO.} \textbf{Bold} and \underline{underline} mark the best and second-best scores, respectively.}
\label{tab:pool_main}
\begingroup
  \fontsize{7.7}{9.0}\selectfont
  \setlength{\tabcolsep}{1.2pt}%
  \setlength{\fboxsep}{0pt}%
  \begin{tabular*}{\linewidth}{@{\extracolsep{\fill}}lc*{4}{!{\hspace{3.5pt}}rrr}@{}}
  \toprule
\multirow{2}{*}{Method} & \multirow{2}{*}{E/D Budget} & \multicolumn{3}{c}{\textbf{FLUX.2-VAE}} & \multicolumn{3}{c}{\textbf{Qwen-Image-2.1-VAE}} & \multicolumn{3}{c}{\textbf{HunyuanImage-3.0-VAE}} & \multicolumn{3}{c}{\textbf{Wan2.2-VAE}}\\
\cmidrule(lr){3-5}\cmidrule(lr){6-8}\cmidrule(lr){9-11}\cmidrule(l){12-14}
 &  & LPIPS$\downarrow$ & PSNR$\uparrow$ & SSIM$\uparrow$ & LPIPS$\downarrow$ & PSNR$\uparrow$ & SSIM$\uparrow$ & LPIPS$\downarrow$ & PSNR$\uparrow$ & SSIM$\uparrow$ & LPIPS$\downarrow$ & PSNR$\uparrow$ & SSIM$\uparrow$\\\midrule
Vanilla & 100/100 & 0.963 & 7.67 & 0.081 & 0.742 & 11.57 & 0.139 & 0.704 & 9.19 & 0.135 & 0.698 & 12.32 & 0.170\\
\poolgroup{Training-Based Baselines}
REED-VAE & 100/100 & 0.749 & 11.63 & 0.146 & 0.619 & 13.56 & 0.223 & 0.695 & 10.43 & 0.065 & 0.660 & 12.64 & 0.157\\
SRD-RR & 400/400 & 0.808 & 7.97 & 0.143 & 0.846 & 11.92 & 0.152 & 0.698 & 11.19 & 0.222 & 0.824 & 11.54 & 0.210\\
\poolgroup{Training-Free Baselines}
VAE-LFA & 100/100 & 0.989 & 10.98 & 0.096 & 0.707 & 13.59 & 0.190 & 0.704 & 10.59 & 0.182 & 0.666 & 14.93 & 0.287\\
D\'ej\`a-VAE & 200/100 & 0.121 & 24.41 & 0.731 & 0.354 & 20.90 & 0.558 & 0.384 & 20.13 & 0.528 & 0.727 & 12.25 & 0.224\\
\poolgroup{VAE-Loop (Ours, Training-Free)}
RLR ($m{=}1$) & 200/200 & 0.341 & 20.78 & 0.549 & 0.273 & 22.87 & 0.655 & 0.387 & 19.66 & 0.535 & 0.278 & 22.68 & 0.615\\
RLR ($m{=}2$) & 300/300 & 0.110 & 26.01 & 0.750 & 0.092 & 27.26 & 0.801 & 0.199 & 24.10 & 0.691 & 0.118 & 25.92 & 0.736\\
RLR-C ($p{=}1$) & 200/200 & \textbf{0.024} & \textbf{31.60} & \textbf{0.889} & \textbf{0.050} & \textbf{30.59} & \textbf{0.874} & \textbf{0.078} & \textbf{29.05} & \textbf{0.814} & \textbf{0.053} & \textbf{29.44} & \textbf{0.826}\\
RLR-C ($p{=}4$) & 125/125 & \underline{0.037} & \underline{30.08} & \underline{0.865} & \underline{0.067} & \underline{29.30} & \underline{0.846} & \underline{0.145} & \underline{26.40} & \underline{0.761} & \underline{0.095} & \underline{27.64} & \underline{0.779}\\
\bottomrule
  \end{tabular*}%
  \endgroup
\par\vspace{5pt}
\caption{\textbf{Video reconstruction after 20 rounds on MCL-JCV.} Formatting follows Table~\ref{tab:pool_main}.}
\label{tab:pool_video}
\begingroup
  \fontsize{7.7}{9.0}\selectfont
  \setlength{\tabcolsep}{1.2pt}%
  \setlength{\fboxsep}{0pt}%
  \begin{tabular*}{\linewidth}{@{\extracolsep{\fill}}lc*{4}{!{\hspace{3.5pt}}rrr}@{}}
  \toprule
\multirow{2}{*}{Method} & \multirow{2}{*}{E/D Budget} & \multicolumn{3}{c}{\textbf{Wan2.1-VAE}} & \multicolumn{3}{c}{\textbf{LTX-Video-VAE}} & \multicolumn{3}{c}{\textbf{HunyuanVideo-VAE}} & \multicolumn{3}{c}{\textbf{CogVideoX-VAE}}\\
\cmidrule(lr){3-5}\cmidrule(lr){6-8}\cmidrule(lr){9-11}\cmidrule(l){12-14}
 &  & LPIPS$\downarrow$ & PSNR$\uparrow$ & SSIM$\uparrow$ & LPIPS$\downarrow$ & PSNR$\uparrow$ & SSIM$\uparrow$ & LPIPS$\downarrow$ & PSNR$\uparrow$ & SSIM$\uparrow$ & LPIPS$\downarrow$ & PSNR$\uparrow$ & SSIM$\uparrow$\\\midrule
Vanilla & 20/20 & 0.544 & 18.63 & 0.468 & 0.601 & 18.46 & 0.532 & 0.529 & 20.37 & 0.524 & 0.453 & 21.81 & 0.603\\
\poolgroup{Training-Based Baselines}
REED-VAE & 20/20 & 0.286 & 24.37 & 0.711 & 0.485 & 16.52 & 0.342 & 0.336 & 22.88 & 0.609 & 0.569 & 17.79 & 0.398\\
SRD-RR & 80/80 & 0.765 & 11.97 & 0.271 & 0.906 & 11.38 & 0.331 & 0.702 & 14.91 & 0.352 & 0.761 & 10.12 & 0.270\\
\poolgroup{Training-Free Baselines}
VAE-LFA & 20/20 & 0.493 & 20.08 & 0.547 & 0.584 & 18.67 & 0.530 & 0.494 & 21.96 & 0.592 & 0.398 & 22.66 & 0.641\\
D\'ej\`a-VAE & 40/20 & 0.107 & 28.39 & 0.796 & 0.539 & 18.19 & 0.501 & 0.137 & 27.92 & 0.783 & 0.149 & 28.36 & 0.806\\
\poolgroup{VAE-Loop (Ours, Training-Free)}
RLR ($m{=}1$) & 40/40 & 0.114 & 29.11 & 0.832 & 0.252 & 26.63 & 0.773 & 0.113 & 29.60 & 0.842 & 0.138 & 29.36 & 0.842\\
RLR ($m{=}2$) & 60/60 & \underline{0.065} & \underline{31.17} & \underline{0.872} & \underline{0.183} & \underline{28.69} & \underline{0.812} & \underline{0.062} & \underline{31.63} & \underline{0.881} & \underline{0.094} & 30.75 & 0.879\\
RLR-C ($p{=}1$) & 40/40 & \textbf{0.044} & \textbf{32.91} & \textbf{0.901} & \textbf{0.146} & \textbf{29.68} & \textbf{0.833} & \textbf{0.040} & \textbf{33.38} & \textbf{0.907} & \textbf{0.071} & \textbf{32.87} & \textbf{0.904}\\
RLR-C ($p{=}4$) & 25/25 & 0.112 & 30.58 & 0.863 & 0.202 & 28.48 & 0.805 & 0.088 & 31.19 & 0.871 & 0.099 & \underline{31.49} & \underline{0.882}\\
\bottomrule
  \end{tabular*}%
  \endgroup
\end{table*}
\paragraph{Baselines and \method{} configurations.}
Vanilla encodes and decodes the input once per round. We adapt two \emph{training-based} baselines to each VAE. REED-VAE~\citep{reed} fine-tunes the decoder with MSE and LPIPS to match the first reconstruction after repeated passes. SRD-RR~\citep{srdrr} trains a latent correction predictor to minimize reconstruction MSE against the original input. The two \emph{training-free} baselines, VAE-LFA~\citep{vaelfa} and D\'ej\`a-VAE~\citep{deja}, adjust low-frequency latent statistics and apply a correction in a calibrated PCA basis, respectively.

Both \RLR{} and \RLRC{} are \emph{training-free}. We evaluate \RLR{} with $m\in\{1,2\}$ and \RLRC{} with $p\in\{1,4\}$. Unless otherwise specified, both use the Vanilla reconstruction at round one and begin refinement at round two with $\alpha=1$.

\begin{figure}[!t]
\centering
\includegraphics[width=\linewidth]{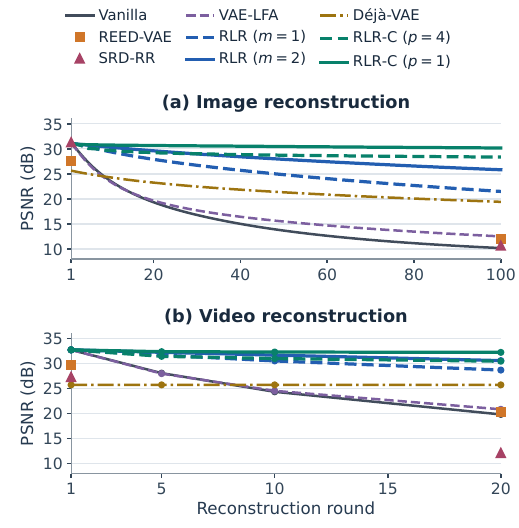}
\caption{\textbf{PSNR over successive rounds.} Each panel averages four VAEs. Markers indicate measured video rounds.}
\label{fig:rounds}
\end{figure}

\subsection{Main Results}
\paragraph{Comparison with existing methods.}
We compare \method{} with Vanilla and four prior methods across eight VAEs (Tables~\ref{tab:pool_main} and~\ref{tab:pool_video}). Two-step \RLR{} outperforms every baseline on all three metrics for each VAE. With one update per round, \RLRC{} ranks first in all 24 comparisons.

\paragraph{Within-round refinement.}
Section~\ref{sec:drift} shows that successive refinement steps reduce the latent residual within a round. Does this also improve fidelity to the original input many rounds later? After 100 image rounds, mean LPIPS falls from 0.777 with Vanilla to 0.320 with one \RLR{} step and 0.130 with two. After 20 video rounds, the corresponding scores are 0.532, 0.154, and 0.101. The second step also improves PSNR and SSIM on all eight VAEs.

\paragraph{Cross-round reuse.}
The alignment of consecutive corrections in Section~\ref{sec:drift} suggests that each round can build on the previous correction. To isolate the effect of this starting point, we compare one-step \RLR{} with \RLRC{} ($p=1$) at the same budget. Carrying the correction forward reduces mean final LPIPS from 0.320 to 0.051 on images and from 0.154 to 0.075 on videos.

Even against two-step \RLR{}, the advantage of reuse grows over time (Figure~\ref{fig:rounds}). On images, the mean PSNR advantage of \RLRC{} ($p=1$) grows from 0.10\,dB at round 5 to 4.35\,dB at round 100. On videos, it grows from 0.12\,dB at round 5 to 1.65\,dB at round 20.

Updating every fourth round cuts the budget by 58.3\% relative to two-step \RLR{} on images (125 vs.\ 300 per network), while improving all three metrics on all four image VAEs. On video, five updates in 20 rounds suffice to outperform one-step \RLR{} on LPIPS for every VAE.

\begin{figure*}[!t]
\centering
\includegraphics[width=\linewidth]{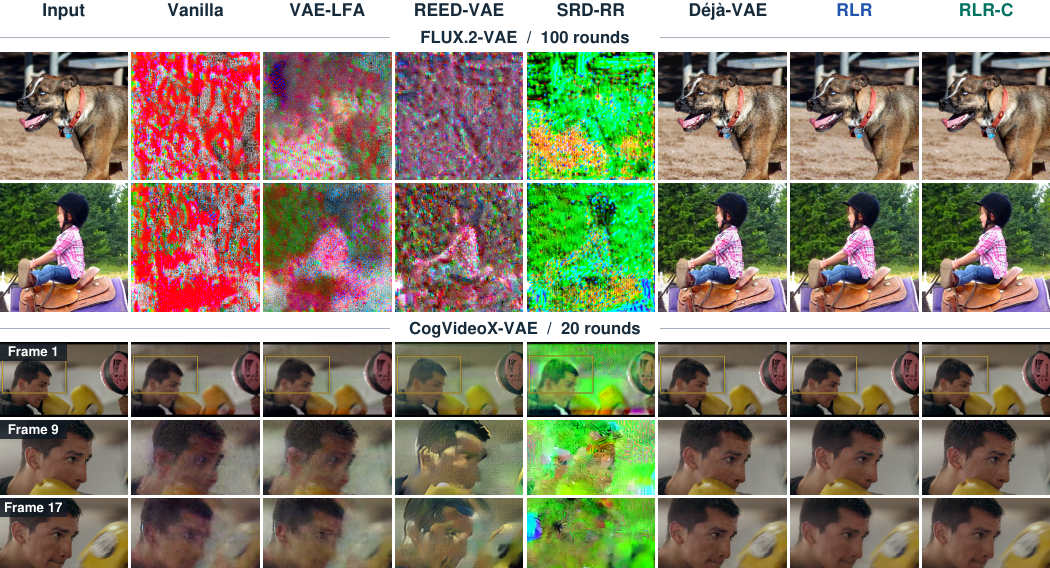}
\caption{\textbf{Repeated image and video reconstruction.} \RLR{} takes two steps per round; \RLRC{} updates every four rounds.}
\label{fig:exp_qual}
\end{figure*}

\begin{table}[!ht]
\centering
\caption{\textbf{Single-round reconstruction.} \RLR{} takes one step with $\alpha=0.5$.}
\label{tab:single_round}
\fontsize{7.8}{9.5}\selectfont
\setlength{\tabcolsep}{1.5pt}
\begin{tabular*}{\linewidth}{@{\extracolsep{\fill}}lcc@{\hspace{6pt}}cc@{}}
\toprule
\multirow{2}{*}{VAE} & \multicolumn{2}{c}{\textbf{Vanilla}} & \multicolumn{2}{c@{}}{\textbf{\RLR{}}}\\
\cmidrule(lr){2-3}\cmidrule(l){4-5}
& LPIPS$\downarrow$ & PSNR$\uparrow$ & LPIPS$\downarrow$ & PSNR$\uparrow$\\
\midrule
FLUX.2-VAE & 0.014 & 32.78 & \textbf{0.011} & \textbf{33.53}\\
Qwen-Image-2.1-VAE & 0.043 & 31.63 & \textbf{0.040} & \textbf{31.72}\\
HunyuanImage-3.0-VAE & 0.062 & 29.87 & \textbf{0.054} & \textbf{29.96}\\
Wan2.2-VAE & 0.040 & \textbf{30.08} & \textbf{0.035} & 30.05\\
\midrule
Wan2.1-VAE & 0.037 & 33.25 & \textbf{0.033} & \textbf{33.50}\\
LTX-Video-VAE & 0.121 & 30.06 & \textbf{0.109} & \textbf{30.27}\\
HunyuanVideo-VAE & 0.035 & 33.91 & \textbf{0.032} & \textbf{34.14}\\
CogVideoX-VAE & 0.057 & 33.61 & \textbf{0.048} & \textbf{34.10}\\
\bottomrule
\end{tabular*}
\end{table}

\paragraph{Single-round reconstruction.}
Can refinement improve the first reconstruction, before errors accumulate? We apply one \RLR{} step with $\alpha=0.5$ at round one (Table~\ref{tab:single_round}). LPIPS improves on all eight VAEs, falling by 11.9\% on average (0.0513 to 0.0452). PSNR improves on seven, with a mean gain of 0.26\,dB across all eight.

\subsection{Qualitative Analysis}
Figure~\ref{fig:exp_qual} shows how drift affects color, texture, and facial detail. On FLUX.2-VAE, both \RLR{} and \RLRC{} preserve the dog's red collar and the checks on the rider's shirt. REED-VAE retains the rider's silhouette, but color artifacts obscure the checks. On CogVideoX-VAE, both variants preserve the boxer's facial features and glove contours across frames, even when \RLRC{} updates only once every four rounds.

\begin{figure}[!ht]
\centering
\includegraphics[width=\linewidth]{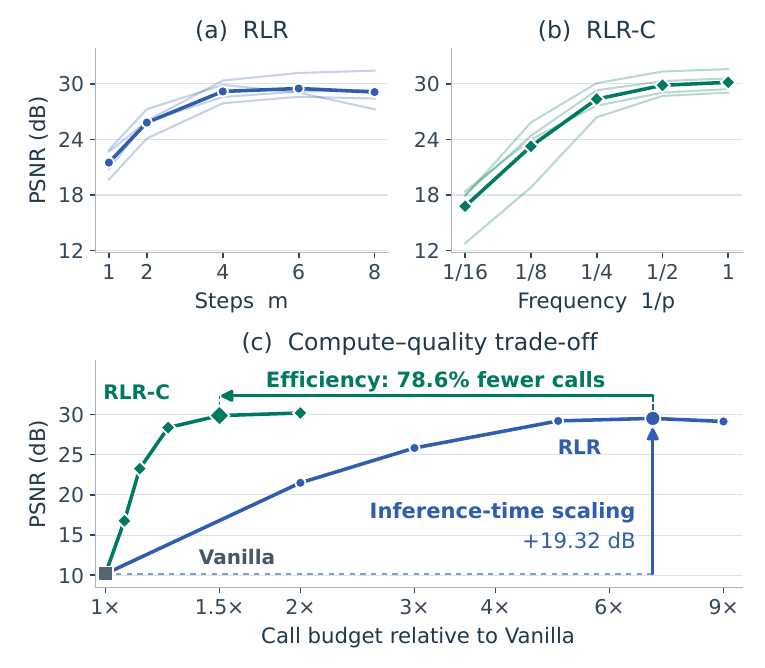}
\caption{\textbf{Inference-time scaling.} Round-100 PSNR versus (a) refinement depth, (b) update frequency, and (c) budget relative to Vanilla. Thin lines show each VAE; thick lines show the mean across four VAEs.}
\label{fig:exp_budget}
\end{figure}

\subsection{Inference-Time Scaling}
Should extra computation go toward more steps within each round or more frequent updates to a shared correction? We vary $m$ and $1/p$ separately on the same 100 COCO images, fixing $\alpha=1$ for 100 rounds.

\paragraph{Scaling within rounds.}
Most of the gain comes from the first four steps, where the latent residual falls fastest (Figure~\ref{fig:drift}b). Increasing $m$ from one to four raises mean PSNR from 21.50 to 29.19\,dB and lowers mean LPIPS by 81.8\%, from 0.320 to 0.058. Mean PSNR peaks at 29.50\,dB with six steps and falls to 29.12\,dB with eight (Figure~\ref{fig:exp_budget}a).

\paragraph{Scaling across rounds.}
More frequent updates improve PSNR on all four VAEs, but the gain per additional call diminishes (Figure~\ref{fig:exp_budget}b). Moving from $p=8$ to $p=4$ adds 12 calls per network and raises mean PSNR by 5.10\,dB. Moving from $p=2$ to $p=1$ adds 50 budgeted calls for a gain of 0.32\,dB.

\paragraph{Compute--quality trade-off.}
Updating every other round gives \RLRC{} a mean PSNR of 29.85\,dB at $1.5\times$ the Vanilla budget (Figure~\ref{fig:exp_budget}c). This exceeds the best mean PSNR of \RLR{} (29.50\,dB at $7\times$ Vanilla) by 0.35\,dB while reducing the budget by 78.6\%.

\begin{figure}[!ht]
\centering
\includegraphics[width=\linewidth]{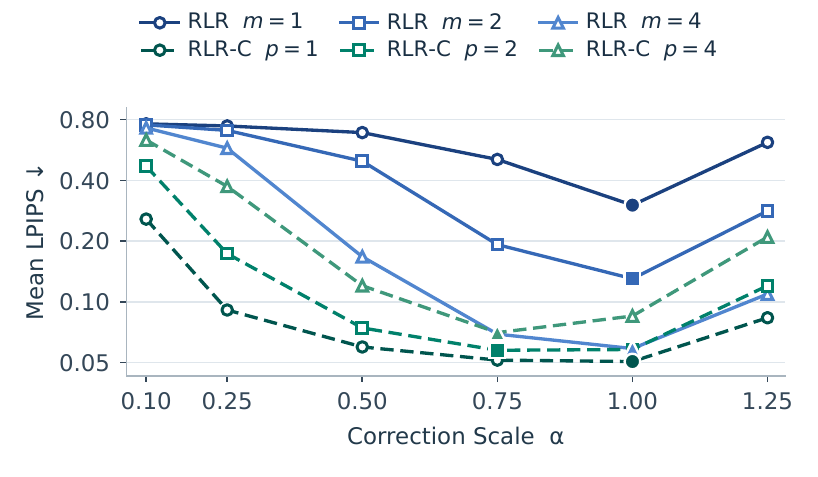}
\caption{\textbf{Effect of the correction scale $\alpha$.} Filled markers indicate the lowest mean LPIPS at round 100 for each configuration.}
\label{fig:alpha}
\end{figure}

\subsection{Ablation Study: Correction Scale}
\label{sec:step_size}
Increasing $m$ recomputes the residual, whereas increasing $\alpha$ amplifies the current update. To see how the preferred scale depends on refinement depth and update frequency, we sweep $\alpha$ on ten COCO images per VAE and average LPIPS across the four image VAEs (Figure~\ref{fig:alpha}).

\paragraph{Refinement depth.}
All four VAEs achieve their lowest LPIPS at $\alpha=1$ for each tested depth ($m=1,2,4$). At this scale, \RLR{} adds the full residual to the decoder input at every step (Equation~\eqref{eq:rlr}). This agrees with the local analysis in Appendix~\ref{app:richardson-convergence}: under its contraction conditions, $\alpha=1$ minimizes the upper bound on the residual contraction factor.

\paragraph{Update interval.}
For \RLRC{} at $p=1$ or $2$, mean LPIPS differs by less than 0.001 between $\alpha=0.75$ and $1$. At $p=4$, reducing $\alpha$ from 1 to 0.75 lowers mean LPIPS by 17.2\% (0.0851 to 0.0704). Thus, a full residual update works best for \RLR{}, while a smaller update benefits \RLRC{} when reused for four rounds.

\begin{figure}[!ht]
\centering
\includegraphics[width=\linewidth]{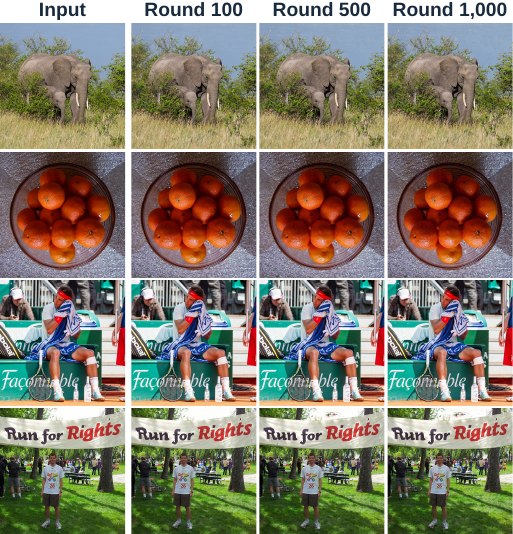}
\caption{\textbf{Long-horizon reconstruction with FLUX.2-VAE.} \RLRC{} updates every four rounds over 1,000 rounds.}
\label{fig:exp_long}
\end{figure}

\subsection{Long-Horizon Reconstruction}
To test whether the benefits of reuse persist beyond 100 rounds, we run FLUX.2-VAE on ten COCO images for 1,000 rounds. With \RLRC{} ($p=4$), mean LPIPS rises from 0.037 at round 100 to 0.069 at round 500 and 0.097 at round 1,000. The final score is 90.3\% lower than Vanilla's 0.998 at a 25\% higher budget per network. The elephant's tusk and the lettering on the banner remain distinct at round 1,000 (Figure~\ref{fig:exp_long}).
\section{Conclusion}
\label{sec:conclusion}
We present \method{}, a training-free framework for reducing reconstruction drift in frozen image and video autoencoders. \RLR{} uses the autoencoder's own feedback to refine the decoder input while keeping the target encoding fixed. Building on our finding that corrections at adjacent rounds tend to align, \RLRC{} carries corrections across rounds and updates them periodically. Across all eight VAEs, one update to the previous correction per round yields lower final LPIPS than two refinement steps from scratch. These results show that even after training, we can improve how faithfully an autoencoder preserves content over repeated use by scaling refinement within rounds and sharing computation across them.
\clearpage
\begingroup\fontsize{9.4}{10.8}\selectfont\setlength{\bibsep}{3pt}\setlength{\parskip}{0pt}

\endgroup
\clearpage
\appendix
\fontsize{9}{10.2}\selectfont
\setlength{\abovedisplayshortskip}{1pt}
\setlength{\belowdisplayshortskip}{2pt}

\setlength{\parskip}{0pt}
\setlength{\abovedisplayskip}{3pt}
\setlength{\belowdisplayskip}{3pt}
\section{Residual Dynamics and Convergence of Richardson Iteration}
\label{app:richardson-convergence}
\subsection{How a correction changes the residual}
\label{app:richardson-residual}
Fix a reconstruction round $t$ and write $b=z_t$. For a candidate decoder input $s$, let $h(s)=G(s)-s$ denote the shift induced by decoding and re-encoding. Starting at $s^0=b$, the initial residual is $r^0=b-G(b)=-h(b)$. The first Richardson step therefore subtracts the measured shift scaled by $\alpha$:
\begin{equation}
s^1=b-\alpha h(b),\qquad r^1=b-G(s^1)=\alpha h(b)-h(s^1).
\end{equation}
For $\alpha=1$, the remaining residual is exactly the difference between the shifts at the original and corrected inputs. A constant shift cancels in one step, even if its magnitude is large.

More generally, substituting $s^{k+1}=s^k+\alpha r^k$ into $r^{k+1}=b-G(s^{k+1})$ gives
\begin{equation}
r^{k+1}=(1-\alpha)r^k+h(s^k)-h(s^{k+1}).
\label{eq:shift-residual}
\end{equation}
If $h$ is $L$-Lipschitz on a region containing the iterates, then
\begin{equation}
\|r^{k+1}\|_2\le (|1-\alpha|+\alpha L)\|r^k\|_2.
\end{equation}
For $\alpha=1$, this bound depends only on the variation of the shift $h$, not on the magnitude of the shift itself.

\subsection{Refinement depth and drift across rounds}
\label{app:depth-drift}
\begin{proposition}[Local convergence of RLR]
Fix $b=z_t$ and let $h$ be $L$-Lipschitz with $L<1$ on the closed ball of radius $R$ around $b$. Suppose
$0<\alpha<2/(1+L)$ and $\alpha\|h(b)\|_2\le(1-q)R$, where $q=|1-\alpha|+\alpha L$. Starting from $s^0=b$, the iterates stay in the ball and converge to the unique solution $s^\star$ of $G(s)=b$ in that ball. After $m$ steps,
\begin{equation}
\|r^m\|_2\le q^m\|r^0\|_2,\qquad
\|s^m-s^\star\|_2\le \frac{\alpha}{1-q}\|r^m\|_2.
\label{eq:rlr-local-bound}
\end{equation}
\end{proposition}
\begin{proof}
The update $T_b(s)=(1-\alpha)s+\alpha[b-h(s)]$ is $q$-Lipschitz on the ball, with $q<1$. For any $s$ in the ball,
\[
\|T_b(s)-b\|_2\le q\|s-b\|_2+\|T_b(b)-b\|_2\le qR+\alpha\|h(b)\|_2\le R.
\]
The contraction mapping theorem now gives existence, uniqueness in the ball, and convergence. Iterating the residual bound above gives the first inequality. For the second, sum the remaining step lengths:
$\|s^m-s^\star\|_2\le\alpha\sum_{j\ge m}\|r^j\|_2\le\alpha\|r^m\|_2/(1-q)$.
\end{proof}
For a given $L$, the bound $q$ is minimized at $\alpha=1$, where $q=L$.

\paragraph{From one round to a finite horizon.}
Consider direct feedback as in Section~\ref{sec:preliminary}. After $m$ steps, $z_{t+1}=G(s_t^m)$, so $z_{t+1}-z_t=-r_t^m$. If the local conditions hold with a common $q<1$ and $\|r_t^0\|_2\le M$ over rounds $a$ through $a+H-1$, then
\begin{equation}
\|z_{a+H}-z_a\|_2
=\left\|\sum_{t=a}^{a+H-1}r_t^m\right\|_2
\le\sum_{t=a}^{a+H-1}\|r_t^m\|_2
\le H M q^m.
\label{eq:rlr-depth-horizon}
\end{equation}
For independent refinement with a fixed target in each round, the bound on latent displacement decreases geometrically with depth and grows linearly with the horizon. Setting $a=2$ accounts for the shared Vanilla first pass. An intervening change to the feedback adds its own encoding error to each increment.

\subsection{Linear Richardson Iteration}
\label{app:linear-richardson}
\begin{proposition}[Linear convergence criterion]
\label{prop:linear-richardson}
Let $A\in\mathbb R^{n\times n}$ be nonsingular, $b\in\mathbb R^n$, and $\alpha>0$. The iteration
\begin{equation}
u^{k+1}=u^k+\alpha(b-Au^k)
\end{equation}
converges to $u^\star=A^{-1}b$ for every initialization if and only if $\rho(I-\alpha A)<1$.
\end{proposition}
\begin{proof}
Set $M=I-\alpha A$ and $e^k=u^k-u^\star$. Since $Au^\star=b$,
\begin{equation}
e^{k+1}=Me^k,\qquad e^k=M^k e^0.
\end{equation}
If $\rho(M)<1$, write $M=PJP^{-1}$ in Jordan form over $\mathbb C$. The powers of each Jordan block with eigenvalue $\lambda\ne0$ contain terms of the form $\binom{k}{j}\lambda^{k-j}$, with $j$ bounded by the block size. Each term tends to zero because $|\lambda|<1$. Blocks with $\lambda=0$ are nilpotent, so their powers eventually vanish. Hence $J^k\to0$, $M^k\to0$, and $e^k\to0$ for every $e^0$.

Conversely, convergence to $u^\star$ from every initialization implies $M^k e^0\to0$ for every real $e^0$. Applying this to a basis shows $M^k\to0$, also on the complexified space. For any eigenpair $Mv=\lambda v$, we then have $M^k v=\lambda^k v\to0$, which requires $|\lambda|<1$. Thus $\rho(M)<1$.
\end{proof}
The residual $r^k=b-Au^k$ also satisfies $r^{k+1}=Mr^k$ and converges to zero. A stronger condition, $\|M\|_2\le q<1$, gives the stepwise bounds $\|e^k\|_2\le q^k\|e^0\|_2$ and $\|r^k\|_2\le q^k\|r^0\|_2$. The spectral-radius criterion alone allows transient growth in the Euclidean norm when $M$ is nonnormal.

\subsection{Nonlinear Richardson Iteration}
\label{app:nonlinear-richardson}
For $\mathcal A(u)=b$, define $T_b(u)=u+\alpha[b-\mathcal A(u)]$. The following contraction conditions ensure convergence.

\begin{proposition}[Nonlinear contraction criterion]
\label{prop:nonlinear-richardson}
Let $K\subseteq\mathbb R^n$ be nonempty, closed, and convex, and let $\mathcal A$ be continuously differentiable on an open neighborhood of $K$. Suppose $\alpha>0$, $T_b(K)\subseteq K$, and
\begin{equation}
\sup_{u\in K}\|I-\alpha J_{\mathcal A}(u)\|_2\le q<1.
\label{eq:nonlinear-convergence-condition}
\end{equation}
Then $\mathcal A(u)=b$ has a unique solution $u^\star$ in $K$. For every $u^0\in K$, nonlinear Richardson iteration converges to $u^\star$, with
\begin{equation}
\|u^k-u^\star\|_2\le q^k\|u^0-u^\star\|_2,
\qquad
\|r^k\|_2\le q^k\|r^0\|_2,
\label{eq:nonlinear-convergence-rates}
\end{equation}
where $r^k=b-\mathcal A(u^k)$.
\end{proposition}
\begin{proof}
For $u,v\in K$, convexity keeps the segment between them in $K$. Integrating the Jacobian gives
\begin{equation}
T_b(u)-T_b(v)
=\int_0^1\!\bigl[I-\alpha J_{\mathcal A}(v+\tau(u-v))\bigr](u-v)\,d\tau.
\end{equation}
Consequently, $\|T_b(u)-T_b(v)\|_2\le q\|u-v\|_2$. Invariance keeps all iterates in $K$, and repeated contraction yields
\begin{equation}
\|u^{k+1}-u^k\|_2\le q^k\|u^1-u^0\|_2.
\end{equation}
For any integer $\ell\ge1$, summing successive differences gives
\begin{equation}
\|u^{k+\ell}-u^k\|_2
\le\frac{q^k(1-q^\ell)}{1-q}\|u^1-u^0\|_2.
\end{equation}
Thus the iterates are Cauchy. Since $K$ is closed, they converge to some $u^\star\in K$. Continuity implies $T_b(u^\star)=u^\star$, and $\alpha\ne0$ implies $\mathcal A(u^\star)=b$. If $v^\star$ were another solution in $K$, contraction would give $\|u^\star-v^\star\|_2\le q\|u^\star-v^\star\|_2$, forcing equality of the two solutions.

Applying contraction to $u^k$ and $u^\star$ proves the iterate-error bound. Finally, $u^{k+1}-u^k=\alpha r^k$, so
\begin{equation}
\begin{aligned}
\alpha\|r^{k+1}\|_2
&=\|T_b(u^{k+1})-T_b(u^k)\|_2\\
&\le q\|u^{k+1}-u^k\|_2
=\alpha q\|r^k\|_2.
\end{aligned}
\end{equation}
Induction proves the residual bound.
\end{proof}
The Jacobian condition controls contraction, while $T_b(K)\subseteq K$ ensures that iterations stay where that condition holds. Both are needed for this existence-and-convergence result.
\end{document}